\documentclass[journal]{IEEEtran}
\usepackage{graphicx}
\usepackage{amsmath}
\usepackage[colorinlistoftodos]{todonotes}
\usepackage{subfigure}
\usepackage{multirow}
\usepackage[colorlinks,linkcolor=blue]{hyperref}
\usepackage{pdfpages}
\usepackage{url}
\usepackage{amsfonts}
\usepackage{booktabs}
\usepackage{pifont}
\usepackage{marvosym}
\usepackage{cleveref}

\newcommand{\bfnum}[1]{%
    \leavevmode
    \rlap{#1}\kern0.02pt%
    \rlap{#1}\kern0.02pt%
    \rlap{#1}\kern0.02pt%
    #1%
}

\usepackage[ruled,vlined,linesnumbered]{algorithm2e}
\SetKwInput{KwInput}{Input}
\SetKwInput{KwOutput}{Output}
\SetKwComment{Comment}{$\triangleright$\ }{}
\DontPrintSemicolon

\begin{document}
\title{PPOC-LL: Prototype Learning-based Progressive Offset Correction for Landmark Localization in Medical Images}
\author{
Jingxian Xu$^{1\dagger}$, 
Yuhao Huang$^{1,2\dagger}$,
Rusi Chen$^{1}$,
Yaofei Duan$^{3,4}$,
Tao Tan$^{3}$,
Yanfeng Zhou$^{5}$,
Dong Ni$^{1,5,6,7\ddagger}$\\[4pt]
\small $^{1}$ Medical Ultrasound Image Computing (MUSIC) Lab, Shenzhen University, Shenzhen, China\\
\small $^{2}$ Centre for Artificial Intelligence and Robotics (CAIR), Hong Kong Institute of Science \& Innovation, \\Chinese Academy of Sciences, Hong Kong, China\\
\small $^{3}$ Faculty of Applied Sciences, Macao Polytechnic University, Macau, China\\
\small $^{4}$ Netherlands Cancer Institute, Amsterdam, The Netherlands\\
\small $^{5}$ School of Artificial Intelligence, Shenzhen University, Shenzhen, China\\
\small $^{6}$ School of Biomedical Engineering and Informatics, Nanjing Medical University, Nanjing, China\\
\small $^{7}$ National Engineering Laboratory for Big Data System Computing Technology, Shenzhen University, Shenzhen, China\\[2pt]
\small $\dagger$ Equal contribution. \quad
\small $\ddagger$ Corresponding author: nidong@szu.edu.cn
\thanks{This work was supported by the Frontier Technology Development Program of Jiangsu Province (No. BF2024078), the National Natural Science
Foundation of China (No. 12326619), and the Science and Technology Development Fund of the Macao Special Administrative Region (FDCT) under the FDCT–NSFC Joint Funding Scheme (No. 0095/2026/AFJ).}
}

\maketitle

\begin{abstract}
Accurate anatomical landmark localization in medical images is essential for quantitative clinical measurements. Although multi-stage refinement offers a promising solution to anatomical ambiguity, achieving accurate and reliable landmark correction with limited computational overhead remains challenging. In this work, we propose PPOC-LL, a prototype learning-based progressive offset correction framework for medical landmark localization. First, we develop a multi-scale dynamic perception strategy that progressively samples landmark-centered patches from shared feature pyramids, enabling coarse-to-fine refinement without repeated global feature extraction. Second, we introduce a similarity-driven prototype learning mechanism that matches local features with learnable landmark-specific prototypes for accurate offset estimation. Third, we incorporate error-aware reliability regularization to encourage consistency between local matching confidence and actual localization errors. Experiments on three datasets demonstrate that PPOC-LL outperforms all evaluated fully supervised methods in terms of mean radial error (MRE), achieving 1.09 mm and 1.43 mm on CE-Test1 and CE-Test2, 7.34 pixels on FHU, and 12.28 pixels on IUGC. These results highlight the effectiveness of PPOC-LL in achieving accurate medical landmark localization while maintaining a compact model architecture.
\end{abstract}


\section{Introduction}
\label{sec:introduction}
Anatomical landmark localization plays a fundamental role in quantitative medical image analysis, supporting various clinical applications such as craniofacial assessment~\cite{wang2015evaluation,wang2016benchmark}, intrapartum fetal monitoring~\cite{bai2026iugc}, and fetal cardiac evaluation~\cite{zhang2025you}. 
Accurate localization is essential for reliable anatomical measurements and subsequent clinical assessments~\cite{xu2026rethinking}. 
However, manual annotation is labor-intensive and subject to inter-observer variability. Moreover, medical images, especially ultrasound modalities, often exhibit low tissue contrast, ambiguous anatomical boundaries, and substantial appearance variations, making precise automated localization challenging.

Deep learning has achieved remarkable progress in various medical image analysis tasks, including segmentation~\cite{huang2022online,huang2024segment,huang2025flip}, classification~\cite{wang2020auto,huang2023fourier,duan2026generative}, synthesis~\cite{liang2022sketch,zhou2024heartbeat,duan2025fetalflex,zhou2026onuvs}, etc.
Similarly, medical landmark localization has also witnessed significant progress with the development of deep models~\cite{payer2019integrating,huang2024landmark,elbatel2026medsapiens}.
However, precise landmark localization remains challenging in anatomically ambiguous regions, where single-stage predictions may fail to distinguish subtle differences between target landmarks and surrounding structures.
Multi-stage refinement offers a promising solution by progressively incorporating local contextual information, yet achieving accurate and reliable localization with limited computational overhead remains challenging.

Effective multi-stage landmark localization requires accurate and efficient refinement of intermediate predictions, which involves three key challenges.
First, different refinement stages may demand different levels of contextual information.
Early corrections benefit from broader anatomical context, whereas later refinements require fine-grained local details. 
Second, anatomically similar structures may exhibit ambiguous local appearances, making it difficult to estimate accurate offsets from local features alone.
Finally, the confidence of intermediate predictions may not consistently reflect their actual localization errors, potentially affecting the stability of successive corrections. 
In summary, these challenges motivate the development of a refinement framework that integrates multi-scale contextual information, discriminative landmark representations, and reliable position correction.

In this manuscript, to address these difficulties, we propose PPOC-LL, a Prototype learning-based Progressive Offset Correction framework for accurate and efficient medical Landmark Localization.
We highlight that this work is an extended version of our accepted MICCAI MLMI workshop paper~\cite{xu2026rethinking}, and our main contributions are summarized as follows:

\begin{enumerate}
    \item We develop a multi-scale dynamic perception strategy that progressively samples landmark-centered patches from shared feature pyramids. By leveraging broader contextual information at early stages and finer spatial details at later stages, the proposed strategy enables efficient coarse-to-fine landmark refinement without repeated global feature extraction operations.

    \item We introduce a similarity-driven prototype learning mechanism that employs learnable landmark-specific prototypes to guide local feature matching and accurate offset estimation, enhancing discrimination between anatomically similar structures.

    \item We propose an error-aware reliability regularization that encourages consistency between local matching confidence and actual localization errors, improving the stability and accuracy of progressive refinement.
\end{enumerate}

Extensive experiments on three medical landmark localization datasets spanning three anatomical regions and two imaging modalities demonstrate the effectiveness of PPOC-LL. The remainder of this paper is organized as follows. 
Specifically, Section~\ref{sec:related_work} reviews related work;
Section~\ref{sec:method} presents the proposed method;
Section~\ref{sec:exp} reports the experimental results and analysis;
Section~\ref{sec:discussion} discusses the findings and limitations;
Finally, Section~\ref{sec:conclusion} concludes the overall paper.

\section{Related work}
\label{sec:related_work}
\subsection{Landmark Localization in Natural Images}

Landmark localization has been extensively studied in natural-image analysis, particularly for human pose estimation and facial landmark detection.
Early deep learning methods formulated landmark localization as direct coordinate regression from global image representations~\cite{toshev2014deeppose,wu2017facial}.
Despite their compact end-to-end formulation, directly mapping global features to numerical coordinates provides limited explicit modeling of spatial distributions.

To better preserve spatial information, heatmap-based formulations subsequently became a dominant paradigm, where each landmark is represented by a spatial response map and localized according to its peak. Representative architectures, such as Stacked Hourglass~\cite{newell2016stacked} and HRNet~\cite{sun2019deep}, further improved keypoint localization by exploiting multi-scale and high-resolution representations. Beyond conventional peak-based decoding, integral regression~\cite{sun2018integral} and differentiable spatial-to-numerical transformation~\cite{nibali2018numerical} converted spatial response distributions into continuous coordinates, bridging heatmap representation and coordinate regression. 

More recent studies have focused on improving localization precision and mitigating the discretization errors inherent in conventional heatmap representations. DARK~\cite{zhang2020distribution} introduced distribution-aware encoding and decoding to obtain more accurate sub-pixel coordinates, while residual log-likelihood estimation~\cite{li2021human} modeled the underlying coordinate distribution within a regression framework. SimCC~\cite{li2022simcc} further reformulated two-dimensional keypoint localization as independent coordinate classification along the horizontal and vertical axes, reducing dependence on high-resolution heatmaps.

These advances have established a mature methodological foundation for landmark localization in natural images. However, anatomical landmark localization in medical images poses additional challenges, including low tissue contrast, ambiguous local appearances, imaging artifacts, and substantial variations across subjects and imaging modalities.

\subsection{Single-stage Medical Landmark Localization}

Current single-stage medical landmark localization methods largely follow the regression paradigms established in natural-image analysis. To accommodate complex anatomical structures and appearance variations, considerable efforts have focused on enhancing feature representations. Oh et al.~\cite{oh2020deep} introduced anatomical context feature learning to improve cephalometric landmark detection, while Chen et al.~\cite{chen2019cephalometric} employed attentive feature pyramid fusion and regression voting to integrate multi-scale features for accurate localization.

Several typical studies have introduced specialized supervision strategies and anatomical priors to improve landmark localization. Payer et al.~\cite{payer2019integrating} incorporated spatial configuration modeling into heatmap regression to capture anatomical relationships among landmarks. Zhou et al.~\cite{zhou2021learn} proposed a fine-grained adaptive loss to jointly optimize network parameters and target heatmap precision, while Hu et al.~\cite{hu2021joint} exploited complementary information between landmarks and anatomical structures through joint learning. More recently, Huang et al.~\cite{huang2024landmark} introduced a generative distribution prior to constrain landmark predictions with learned anatomical relationships. Wu et al.~\cite{wu2024cephalometric} further explored prototype-based landmark matching and relation mining to improve cephalometric landmark localization across different age groups.

Recent studies have further advanced single-stage landmark localization through anatomical modeling, adaptive frameworks, and foundation models. 
For example, Wu et al.~\cite{wu2026celda+} introduced geometry regularization and relation mining to further improve localization performance.
Ertl et al.~\cite{ertl2026nnlandmark} developed a self-configuring framework that integrates tailored heatmap generation, loss design, and inference strategies for 3D medical landmark detection.
Elbatel et al.~\cite{elbatel2026medsapiens} introduced MedSapiens, leveraging pretrained human pose representations to improve generalization across diverse medical landmark localization tasks. 
Hou et al.~\cite{houhigh} combined DINOv3 features with multi-scale decoding and differentiable coordinate regression for ultrasound biometry. 
Duan et al.~\cite{duanlandworld} proposed LandWorld, integrating a shared foundation encoder with dual-consistency semi-supervised learning and landmark-aware latent predictive modeling for multi-task ultrasound biometry.

Despite these advances, the above single-stage methods typically estimate landmark positions in a single forward pass, without explicitly revisiting and correcting initial predictions. 
In contrast, multi-stage approaches enable progressive refinement by incorporating local contextual information around intermediate landmark estimates, potentially improving localization precision in anatomically ambiguous regions.

\subsection{Multi-stage Medical Landmark Localization}

To overcome the limitations of single-stage localization, multi-stage approaches have been extensively investigated to progressively refine landmark predictions using local contextual information. 
Early studies formulated landmark localization as a sequential decision-making problem through reinforcement learning (RL), which have been widely used in plane localization tasks~\cite{yang2021searching,yang2021agent,zou2022agent}. 
For example, Alansary et al.~\cite{alansary2019evaluating} employed RL agents to navigate toward target anatomical landmarks in 3D fetal head ultrasound, adult brain$\&$cardiac MRI. 
Vlontzos et al.~\cite{vlontzos2019multiple} further introduced a multi-agent RL framework to simultaneously localize multiple landmarks by exploiting their spatial relationships. Although these approaches enable progressive landmark localization, their sequential decision-making processes may introduce computational overhead and training complexity.

Alternatively, cascaded and coarse-to-fine frameworks have been widely explored to improve localization accuracy through successive predictions. Zeng et al.~\cite{zeng2021cascaded} proposed cascaded convolutional networks for multi-level cephalometric landmark regression. He et al.~\cite{he2023cascade} developed a cascade-refine model to improve landmark localization in high-resolution orthodontic images. Khan et al.~\cite{khan2024enhancing} further investigated a two-stage cascaded CNN framework for multi-resolution and multi-modal cephalometric landmark detection.
Although the above cascaded approaches improve localization accuracy by integrating global and local information, they often require additional network components or repeated feature extraction, leading to increased computational complexity.

More recent studies have explored efficient and flexible refinement architectures for medical landmark localization. Dai et al.~\cite{dai2024cephalometric} proposed a dual-encoder Transformer framework that progressively refines coarse landmark predictions through layer-wise coordinate updates. 
Zhou et al.~\cite{zhou2026celr} subsequently developed CeLR, employing a cross-attention-based decoder to refine initial landmark estimates. In ultrasound biometry, Song and Chi~\cite{song2026pulse} explored geometry-guided landmark refinement, while Rasaee and Rivaz~\cite{rasaee2026unified} incorporated anatomical retrieval priors into a coarse-to-fine localization framework.

Despite these satisfactory advances, accurately distinguishing anatomically similar structures during successive landmark correction remains challenging, particularly under limited computational budgets. Moreover, the reliability of intermediate predictions is not always explicitly considered, potentially affecting the stability of progressive refinement.

\section{Method}
\label{sec:method}
\begin{figure*}[!h]
    \centering
    \includegraphics[width=1.0\textwidth]{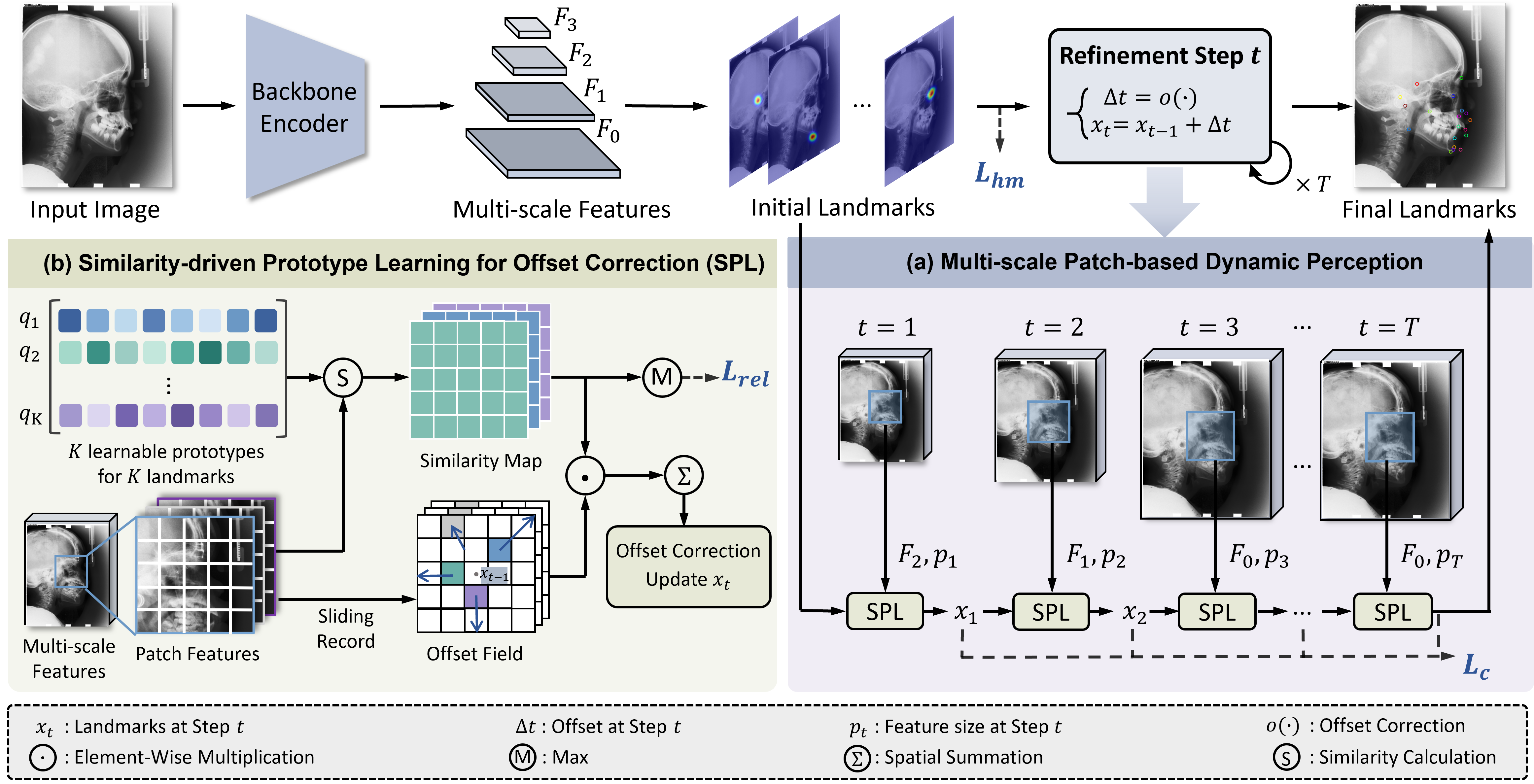}
    \caption{Illustration of our proposed PPOC-LL. A cephalometric X-ray image is used as an illustrative example.}
    \label{fig:method}
\end{figure*}

Fig.~\ref{fig:method} illustrates the overall architecture of our proposed PPOC-LL, which formulates landmark localization as a progressive coordinate correction process through iterative offset estimation. Given an input medical image, a shared backbone equipped with a feature pyramid network (FPN)~\cite{lin2017feature} first extracts multi-scale feature representations and generates landmark heatmaps. The initial landmark coordinates are then obtained through soft-argmax decoding~\cite{sun2018integral}, providing coarse estimates for subsequent refinement.

Building upon these initial estimates, a multi-scale dynamic perception strategy progressively samples landmark-centered patches from shared feature pyramids, enabling efficient coarse-to-fine refinement without repeated global feature extraction. Subsequently, a similarity-driven prototype learning mechanism matches local features with learnable landmark-specific prototypes to estimate coordinate offsets for progressive position correction. Furthermore, an error-aware reliability regularization is introduced to encourage consistency between local matching confidence and localization errors, thereby improving the stability of progressive refinement.

\subsection{Multi-scale Perception for Progressive Optimization}

Existing single-stage landmark localization methods typically rely on global feature representations, which may struggle to distinguish anatomically similar structures and achieve precise localization. 
Although multi-scale solutions~\cite{chen2019cephalometric,houhigh} provide rich representations at different spatial resolutions, using a fixed feature scale throughout iterative refinement may not adequately accommodate the varying requirements of different correction stages. 
Specifically, early refinement steps generally require broader anatomical context to correct large localization errors, whereas later steps benefit from finer spatial details for precise coordinate adjustment. 
To address this issue, we develop a multi-scale dynamic perception strategy that progressively extracts local feature patches from different pyramid levels following a coarse-to-fine schedule.

Given an input image $I$, the backbone equipped with an FPN generates multi-scale feature maps $\mathcal{F}=\{F_0,F_1,F_2,F_3\}$.
Starting from the initial landmark coordinates $\mathbf{x}_0$, the proposed framework performs $T$ refinement steps to progressively optimize landmark positions.
At each refinement step $t\in\{1,\ldots,T\}$, a feature map $F_{l_t}$ is selected according to a predefined refinement schedule, where $l_t$ denotes the corresponding pyramid level.
For each landmark $k$, a local feature patch $P_{t,k}$ of size $p_t \times p_t$ is sampled around the previous landmark estimate $\mathbf{x}_{t-1,k}$ using bilinear interpolation.
This operation enables continuous spatial sampling while avoiding repeated global feature extraction, as the multi-scale feature maps are shared across all refinement steps.

In our framework, early refinement steps utilize lower-resolution features with larger receptive fields to capture broader anatomical context, whereas later steps employ higher-resolution features to achieve fine-grained localization. Importantly, the sampling center is updated after each coordinate correction, allowing the local patch to follow the evolving landmark estimate throughout the refinement process. We refer to this step-wise re-centering mechanism as a sliding record, which progressively adjusts the local perception region according to intermediate landmark predictions.

To determine the spatial extent of local perception at each step, we define a search radius ($R_t$) in the input image space and map it to the selected feature pyramid level. The spatial conversion factor between the input image and the ($l_t$)-th feature map is defined as:
\begin{equation}
s_{l_t} = (W - 1)/(W_{l_t} - 1),
\end{equation}
where $W$ and $W_{l_t}$ denote the spatial widths of the input image and the selected feature map, respectively. Accordingly, the feature-space patch size is determined by:
\begin{equation}
p_t = 2 \left\lceil R_t/s_{l_t} \right\rceil + 1,
\end{equation}
where $\lceil\cdot\rceil$ denotes the ceiling operation. This formulation defines a symmetric local search region centered on the current landmark estimate.  This stage-wise sampling strategy enables efficient refinement using multi-scale contextual information.

\subsection{Similarity-driven Prototype Learning for Offset Correction}
\label{sec:2.2}

In progressive landmark refinement, accurate offset estimation requires identifying discriminative anatomical features within the local search region. However, medical images often exhibit substantial appearance variations across subjects and acquisition conditions, while different anatomical landmarks may share similar local patterns. Consequently, directly estimating coordinate offsets from local features can be challenging, particularly in anatomically ambiguous regions. To address this issue, we introduce a similarity-driven prototype learning mechanism that associates each landmark with a learnable semantic prototype, providing a landmark-specific reference for local feature matching and offset estimation.

Specifically, we define a set of learnable prototypes $\mathcal{Q}=\{\mathbf{q}_k\}_{k=1}^{K}$, where $\mathbf{q}_k\in\mathbb{R}^{D}$ represents the semantic prototype of the $k$-th landmark and $D$ denotes the feature dimension. The prototype set $\mathcal{Q}$ is shared across refinement steps and jointly optimized during training. 
At refinement step $t$, the local feature patch $P_{t,k}$, centered at the previous landmark estimate $\mathbf{x}_{t-1,k}$, is projected into the prototype embedding space using a $1\times1$ convolution. The projected local features and the corresponding prototype $q_k\in\mathcal{Q}$ are then $L_2$-normalized to compute their cosine similarity at each spatial location $(i,j)$:
\begin{equation}
M_{t,k}(i,j) = cos(q_{k}, conv(P_{t,k}(i, j))).
\end{equation}

The resulting similarity map $M_{t,k}$ measures the semantic correspondence between the landmark-specific prototype and local features at different spatial locations. To obtain a normalized matching distribution, we apply a temperature-scaled softmax over the similarity scores:
\begin{equation}
m_{t,k}(i,j)=
\frac{\exp\left(\beta M_{t,k}(i,j)/\tau_t\right)}
{\sum_{u,v}\exp\left(\beta M_{t,k}(u,v)/\tau_t\right)},
\end{equation}
where $\beta$ is a similarity scaling factor and $\tau_t$ denotes the temperature at refinement step $t$. Higher matching probabilities indicate stronger correspondence with the target landmark prototype, providing spatial evidence for coordinate correction.

Rather than selecting the position with the maximum similarity, we estimate the coordinate offset as the weighted expectation over a predefined spatial offset field $\Delta_t(i,j)$. The landmark position is then updated as follows:
\begin{equation}
\begin{aligned}
\Delta_{t,k} &= \sum_{i,j}m_{t,k}(i,j)\Delta_t(i,j),\\
\mathbf{x}_{t,k} &= \mathbf{x}_{t-1,k}+\Delta_{t,k}.
\end{aligned}
\end{equation}
where $\Delta_t(i,j)=(\Delta_{t,x},\Delta_{t,y})$ represents the relative displacement from the patch center to location $(i,j)$ at refinement step $t$, with $i,j\in\{0,\ldots,p_t-1\}$. Specifically, $\Delta_{t,x}=(j-\lfloor p_t/2\rfloor)\cdot 2/(W_{l_t}-1)$ and $\Delta_{t,y}=(i-\lfloor p_t/2\rfloor)\cdot 2/(H_{l_t}-1)$, where $H_{l_t}$ and $W_{l_t}$ denote the spatial dimensions of the selected feature map. These offsets are defined in the same normalized coordinate system as the landmark coordinates.

By estimating continuous offsets from the local matching distribution, our proposed prototype learning strategy integrates landmark-specific semantic information into successive coordinate corrections. The updated landmark positions are subsequently used to recenter the feature patches at the next refinement step, enabling progressive localization within the multi-scale dynamic perception framework.

\subsection{Error-aware Reliability Regularization for Stable Training}

During progressive refinement, the local matching distribution provides not only spatial evidence for coordinate correction but also an indication of matching confidence. However, a sharply peaked matching distribution does not necessarily correspond to an accurate landmark prediction, particularly in anatomically ambiguous regions. As a result, coordinate supervision alone may not explicitly enforce consistency between matching confidence and actual localization errors. To address this issue, we introduce an error-aware reliability regularization that incorporates localization accuracy into the supervision of local matching distributions, encouraging more reliable predictions across successive refinement steps.

Specifically, we define the predicted reliability $r_{t,k}$ as the maximum probability of the local matching distribution $m_{t,k}$:

\begin{equation}
r_{t,k}=\max_{i,j}m_{t,k}(i,j). 
\end{equation}

A higher value indicates a more concentrated matching distribution, whereas a lower value reflects greater dispersion. 
To associate matching confidence with the accuracy of the corresponding coordinate correction, we construct an error-aware soft target $\tilde{r}_{t,k}$ based on the Euclidean distance between the refined landmark position $\mathbf{x}_{t,k}$ and its ground truth $\mathbf{x}_k^*$:
\begin{equation}
\tilde{r}_{t,k}=1-\operatorname{clip}\left(\frac{\|\mathbf{x}_{t,k}-\mathbf{x}_k^*\|_2}{\gamma_{\mathrm{norm}}},0,1\right).
\end{equation}
where $\gamma_{\mathrm{norm}}$ denotes the dataset-specific error tolerance $\gamma$ converted into the normalized coordinate space. $\operatorname{clip}(\cdot,0,1)$ restricts the normalized error to $[0,1]$. This formulation assigns higher reliability targets to predictions with smaller localization errors, while predictions reaching/exceeding the specified tolerance receive a target of zero. 
Compared with binary supervision, the continuous target provides a more fine-grained relationship between localization error and expected reliability. During target construction, the refined landmark coordinates are detached from the computational graph to prevent gradients from propagating through the supervision target.

The reliability regularization is formulated as an $L_1$ discrepancy between the predicted reliability and its corresponding error-aware target over all landmarks and refinement steps:
\begin{equation}
\mathcal{L}_{rel}=\frac{1}{K}\sum_{t=1}^{T}\sum_{k=1}^{K}\left|r_{t,k}-\tilde{r}_{t,k}\right|.
\end{equation}

By explicitly relating matching confidence to the accuracy of the resulting coordinate correction, this regularization encourages reliable local matching throughout progressive refinement without introducing additional learnable parameters.

For network optimization, we combine the proposed reliability regularization with two additional supervision terms. The regression loss $\mathcal{L}_{hm}$ employs mean squared error between predicted and target landmark heatmaps. The coordinate refinement loss $\mathcal{L}_{c}$ applies step-wise smooth $L_1$ penalties to refined landmark coordinates, assigning larger weights to later refinement steps. The overall training objective is:
\begin{equation}
\mathcal{L} = \lambda_1 \mathcal{L}_{hm} + \lambda_2 \mathcal{L}_{c} + \lambda_3 \mathcal{L}_{rel},
\end{equation}
where $\lambda_1$-$\lambda_3$ balance the contributions of the loss terms. Together, these objectives supervise initial landmark estimation, progressive coordinate correction, and matching reliability.

\section{Experiments}
\label{sec:exp}
\subsection{Experimental Settings}
\textbf{Datasets.}  
To comprehensively evaluate the proposed PPOC-LL, we conduct experiments on two public datasets, namely the cephalometric dataset (CE)~\cite{wang2016benchmark} and the Intrapartum Ultrasound Grand Challenge dataset (IUGC)~\cite{bai2026iugc}, and one private fetal heart ultrasound dataset (FHU). These datasets cover three anatomical regions across X-ray and ultrasound modalities.

\begin{itemize}
\item \textbf{CE:} The dataset consists of 400 lateral cephalometric X-ray images, each annotated with 19 anatomical landmarks. Following the official data partition, 150 images are used for training, and 150 and 100 images are used for Test1 and Test2, respectively.

\item \textbf{FHU:} The dataset comprises 905 mid-gestation fetal cardiac four-chamber planes, each annotated with 24 anatomical landmarks.
A total of 724 images are used for training and 181 images for testing.

\item \textbf{IUGC:} The dataset contains 801 mid-sagittal intrapartum ultrasound images, with three anatomical landmarks annotated on the pubic symphysis and fetal head for angle of progression (AoP) measurement. 
Following the official fully supervised setting, 300 images are used for training and 501 images for testing.
\end{itemize}

\textbf{Evaluation Metrics.}
For quantitative evaluation, we employ Mean Radial Error (MRE) and Successful Detection Rate (SDR) to assess landmark localization accuracy on the CE and FHU datasets. The SDR thresholds are set to 2, 2.5, 3, and 4 mm for CE, and 3, 4, 6, and 8 pixels for FHU. For IUGC, following the official evaluation protocol~\cite{bai2026iugc}, we report the overall MRE, landmark-wise MRE, and AoP measurement error ($\Delta$AoP) to evaluate both localization accuracy and downstream clinical measurement performance.
MRE is reported in millimeters (mm) for CE and pixels for FHU and IUGC.

\textbf{Implementation Details.} 
PPOC-LL is implemented in PyTorch and trained on a single NVIDIA RTX 4090 GPU. ResNet18 is adopted as the backbone for feature extraction. We employ the AdamW optimizer with a weight decay of $1\times10^{-4}$ and an initial learning rate of $2\times10^{-4}$, following a cosine annealing learning rate schedule. All models are trained for 400 epochs with a batch size of 16. Data augmentation includes flipping, rotation, and transposition.

Input images are resized to $512\times512$ for CE and IUGC, and $256\times256$ for FHU. For progressive refinement, the input-space search radii $R_t$ are set to $\{112,80,48,48,28\}$ for CE and IUGC, and $\{119,56,20,20,12,8\}$ for FHU. Accordingly, the numbers of refinement steps are set to $T=5,6,5$ for CE, FHU, and IUGC, respectively. The corresponding tolerance parameters are set to $\gamma=3,8,3$. The loss weights $\lambda_1$, $\lambda_2$, and $\lambda_3$ are set to 1, 20, and 0.2, respectively.
To reduce the influence of random initialization, experiments involving PPOC-LL and its ablation variants are repeated using three random seeds, and the averaged results are reported. For MRE, the subscript values in the quantitative comparison tables denote the standard deviations of radial errors on the test sets.

\begin{table}[!t]
\centering
\caption{Quantitative comparison on the CE dataset. The best and second-best results are \textbf{bolded} and \underline{underlined}, respectively.}
\label{tab:ce_results}
\scriptsize
\setlength{\tabcolsep}{3.5pt}
\begin{tabular*}{\columnwidth}{@{\extracolsep{\fill}}cccccc}
\toprule
\multicolumn{6}{c}{\textbf{Test1}} \\
\midrule
\multirow{2}{*}{Methods}
& \multirow{2}{*}{MRE$\downarrow$}
& \multicolumn{4}{c}{SDR$\uparrow$} \\
\cmidrule(lr){3-6}
& & 2mm & 2.5mm & 3mm & 4mm \\
\midrule

CenterNet~\cite{zhou2019objects}
& 2.13$_{1.41}$
& 55.43 & 70.32 & 80.57 & 90.49 \\

Multi-Reg~\cite{lee2022cephalometric}
& 1.19$_{\text{\bfnum{0.80}}}$
& 86.42 & 92.00 & 95.54 & \underline{98.53} \\

APR~\cite{zeng2021cascaded}
& 1.34$_{0.92}$
& 81.37 & 89.09 & 93.79 & 97.86 \\

ContextNet~\cite{oh2020deep}
& 1.18$_{1.01}$
& 86.20 & 91.20 & 94.40 & 97.70 \\

AFPF-RV~\cite{chen2019cephalometric}
& 1.17
& 86.67 & \underline{92.67} & 95.54 & \underline{98.53} \\

CH-Net~\cite{mccouat2022contour}
& 1.20
& 83.47 & 89.16 & 92.60 & 96.49 \\

NFDP~\cite{huang2024landmark}
& \underline{1.14}$_{0.93}$
& \underline{87.02} & 92.38 & \underline{95.76} & 98.35 \\

\bfnum{PPOC-LL}
& \bfnum{1.09}$_{\text{\underline{0.87}}}$
& \bfnum{88.49} & \bfnum{93.51}
& \bfnum{95.89} & \bfnum{98.53} \\

\midrule[\heavyrulewidth]
\multicolumn{6}{c}{\textbf{Test2}} \\
\midrule
\multirow{2}{*}{Methods}
& \multirow{2}{*}{MRE$\downarrow$}
& \multicolumn{4}{c}{SDR$\uparrow$} \\
\cmidrule(lr){3-6}
& & 2mm & 2.5mm & 3mm & 4mm \\
\midrule

CenterNet~\cite{zhou2019objects}
& 2.49$_{1.95}$
& 47.68 & 62.53 & 73.72 & 84.42 \\

Multi-Reg~\cite{lee2022cephalometric}
& -
& 74.58 & 81.79 & 87.53 & 94.26 \\

APR~\cite{zeng2021cascaded}
& 1.64$_{\underline{0.91}}$
& 70.58 & 79.53 & 86.05 & 93.32 \\

ContextNet~\cite{oh2020deep}
& \underline{1.46}$_{\text{\bfnum{0.82}}}$
& \bfnum{75.90} & 83.40 & \underline{89.30} & 94.70 \\

AFPF-RV~\cite{chen2019cephalometric}
& 1.48
& 75.05 & 82.84 & 88.53 & 95.05 \\

CH-Net~\cite{mccouat2022contour}
& \underline{1.46}
& 74.63 & \underline{83.58} & 87.21 & 93.79 \\

NFDP~\cite{huang2024landmark}
& \underline{1.46}$_{1.31}$
& 75.11 & 82.48 & 89.16 & \underline{95.16} \\

\bfnum{PPOC-LL}
& \bfnum{1.43}$_{1.25}$
& \underline{75.79} & \bfnum{83.74}
& \bfnum{89.42} & \bfnum{95.53} \\

\bottomrule
\end{tabular*}
\end{table}

\begin{table}[!t]
\centering
\caption{Quantitative comparison on the FHU dataset. The best results are shown in \textbf{bold}, and the second-best ones are \underline{underlined}.}
\label{tab:fhu_results}
{\scriptsize
\setlength{\tabcolsep}{3pt}
\resizebox{\columnwidth}{!}{%
\begin{tabular}{cccccc}
\toprule
\multirow{2}{*}{Methods} 
& \multirow{2}{*}{MRE$\downarrow$} 
& \multicolumn{4}{c}{SDR$\uparrow$} \\
\cmidrule(lr){3-6}
& & 3px & 4px & 6px & 8px \\
\midrule

IntegralNet~\cite{sun2018integral}
& 9.73$_{8.86}$ 
& 11.35 & 18.14 & 34.28 & 49.70 \\

DSNT~\cite{nibali2018numerical}
& 8.92$_{\text{\underline{8.25}}}$ 
& 15.12 & 23.45 & 40.80 & 55.90 \\

HRNet~\cite{wang2020deep}
& 9.95$_{9.15}$ 
& 8.75 & 15.65 & 30.57 & 47.01 \\

SHG~\cite{newell2016stacked}
& 10.30$_{9.62}$ 
& 8.66 & 14.71 & 30.02 & 45.86 \\

NFDP~\cite{huang2024landmark}
& \underline{7.57}$_{\text{\bfnum{6.62}}}$ 
& \bfnum{22.19} 
& \underline{32.83} 
& \underline{51.93} 
& \underline{66.85} \\

\bfnum{PPOC-LL}
& \bfnum{7.34}$_{\text{\bfnum{6.62}}}$ 
& \underline{22.18} 
& \bfnum{34.12} 
& \bfnum{53.91} 
& \bfnum{67.70} \\

\bottomrule
\end{tabular}%
}
}
\end{table}

\begin{table}[!t]
\centering
\caption{Quantitative comparison on the IUGC dataset. The best results are shown in \textbf{bold}, and the second-best ones are \underline{underlined} among fully supervised methods.}
\label{tab:iugc_results}
{\scriptsize
\setlength{\tabcolsep}{3pt}
\resizebox{\columnwidth}{!}{%
\begin{tabular}{ccccccc}
\toprule
\multirow{2}{*}{Strategy} 
& \multirow{2}{*}{Methods} 
& \multirow{2}{*}{MRE$\downarrow$} 
& \multicolumn{3}{c}{MRE$\downarrow$}
& \multirow{2}{*}{$\Delta$AoP$\downarrow$} \\
\cmidrule(lr){4-6}
& & & $PS_R$ & $PS_L$ & $FH_T$ & \\
\midrule

\multirow{3}{*}{\shortstack{Semi-\\supervised}}
& T1~\cite{liu2025noisy} 
& 13.16$_{6.25}$ 
& 8.56$_{5.01}$ 
& 9.19$_{6.77}$ 
& 21.73$_{16.05}$ 
& 4.42$_{4.79}$ \\

& T2~\cite{ma2025unlabeled} 
& 11.67$_{6.34}$ 
& 6.53$_{4.38}$ 
& 8.60$_{5.06}$ 
& 19.90$_{17.54}$ 
& 3.81$_{3.12}$ \\

& T8~\cite{deng2025two} 
& 12.82$_{6.14}$ 
& 7.81$_{5.15}$ 
& 9.25$_{7.64}$ 
& 21.42$_{15.88}$ 
& 4.57$_{7.90}$ \\

\midrule

\multirow{3}{*}{\shortstack{Fully-\\supervised}}
& T4~\cite{yang2025dsnt} 
& \underline{14.77}$_{\text{\bfnum{5.91}}}$ 
& \underline{9.06}$_{\text{\underline{5.70}}}$ 
& \underline{11.57}$_{\text{\bfnum{7.53}}}$ 
& \underline{23.69}$_{\text{\bfnum{14.83}}}$ 
& \underline{4.70}$_{\text{\underline{5.26}}}$ \\

& T10~\cite{tang2025heatmap} 
& 21.83$_{19.89}$ 
& 10.67$_{9.27}$ 
& 15.62$_{25.74}$ 
& 39.19$_{51.87}$ 
& 8.37$_{14.64}$ \\

& \bfnum{PPOC-LL} 
& \bfnum{12.28}$_{\text{\underline{12.30}}}$ 
& \bfnum{8.12}$_{\text{\bfnum{5.46}}}$ 
& \bfnum{9.49}$_{\text{\underline{9.54}}}$ 
& \bfnum{19.23}$_{\text{\underline{16.18}}}$ 
& \bfnum{4.33}$_{\text{\bfnum{4.54}}}$ \\

\bottomrule
\end{tabular}%
}
}
\end{table}

\subsection{Comparison with State-of-the-Art Methods}

We compare the proposed PPOC-LL with various state-of-the-art landmark localization methods across three medical datasets, as summarized in Tables~\ref{tab:ce_results}, \ref{tab:fhu_results}, and \ref{tab:iugc_results}. Specifically, seven and five competing methods are included for CE and FHU, respectively. For IUGC, we report the results of both semi-supervised (T1/T2/T8) and fully supervised (T4/T10) methods following the official benchmark~\cite{bai2026iugc}.

\textbf{Results on CE.} As shown in Table~\ref{tab:ce_results}, on the CE dataset, PPOC-LL achieves the lowest MREs of 1.09 mm and 1.43 mm on Test1 and Test2, respectively. Compared with NFDP, PPOC-LL reduces the MRE by 0.05 mm and 0.03 mm on the two test sets, respectively. Meanwhile, the standard deviations of radial errors decrease from 0.93 to 0.87 mm on Test1 and from 1.31 to 1.25 mm on Test2. In terms of SDR, PPOC-LL achieves the highest or joint-highest results across most distance thresholds on both test sets. These results demonstrate the effectiveness of our progressive offset correction framework in improving cephalometric landmark localization.

\textbf{Results on FHU.} Table~\ref{tab:fhu_results} shows the results on FHU dataset. 
PPOC-LL achieves the lowest MRE of 7.34 pixels, compared with 7.57 pixels achieved by NFDP. Moreover, PPOC-LL obtains the highest SDRs of 34.12\%, 53.91\%, and 67.70\% at thresholds of 4, 6, and 8 pixels, respectively, while achieving comparable performance to NFDP at the strict threshold of 3 pixels. These results demonstrate the applicability of PPOC-LL to fetal cardiac landmark localization, where complex anatomical structures and ambiguous tissue boundaries pose considerable challenges to accurate localization.

\textbf{Results on IUGC.} For IUGC dataset (Table~\ref{tab:iugc_results}), PPOC-LL outperforms all fully supervised competitors across all metrics, achieving an overall MRE of 12.28 pixels and an AoP error of $4.33^\circ$. Compared with T4, PPOC-LL reduces the overall MRE by 16.86\% and improves the localization accuracy of all three anatomical landmarks. Notably, without utilizing additional unlabeled data, PPOC-LL achieves competitive performance compared with semi-supervised methods. These results further demonstrate the potential of PPOC-LL for landmark-based clinical measurements in intrapartum ultrasound.

\begin{figure*}[!t]
    \centering
    \includegraphics[width=1.0\textwidth]{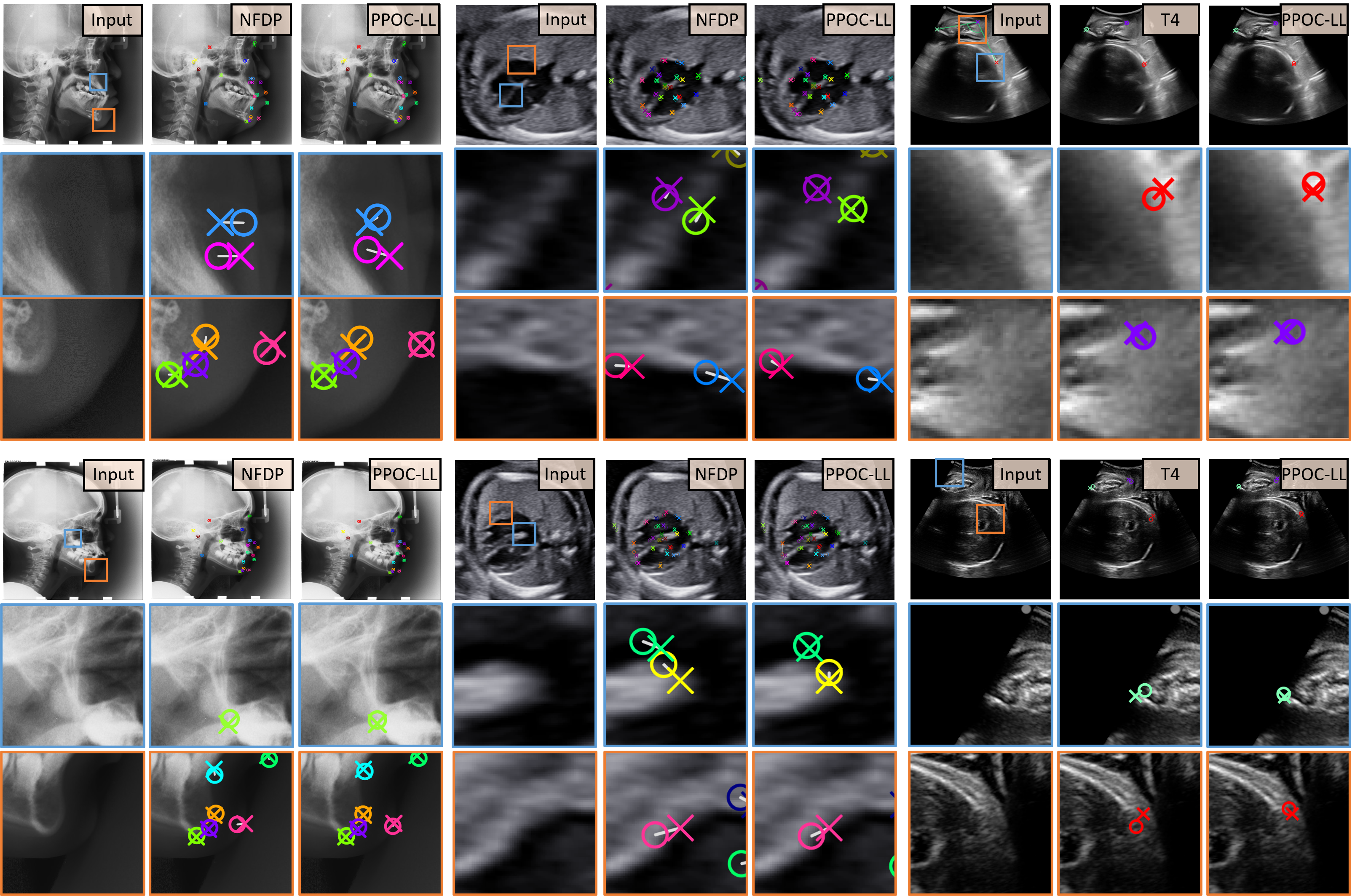}
    \caption{
    Qualitative comparison of landmark localization on the CE, FHU, and IUGC datasets. PPOC-LL is compared with NFDP on CE and FHU, and with T4 on IUGC. Zoomed-in patches are provided for detailed comparison between predicted landmarks (circles) and ground-truth landmarks (crosses).}  
    \label{fig:vis_all}
\end{figure*}

\textbf{Qualitative Comparison.} Fig.~\ref{fig:vis_all} presents representative qualitative results on the three datasets. Specifically, we compare PPOC-LL with NFDP on CE and FHU, and with T4 on IUGC. The zoomed-in \textcolor{blue}{blue} and \textcolor{orange}{orange} regions provide detailed comparisons and visualizations between predicted and ground-truth landmarks. It can be observed that PPOC-LL generally produces predictions closer to the ground-truth locations, particularly in anatomically ambiguous regions.

\begin{figure}[!t]
    \centering
    \includegraphics[width=0.8\linewidth]{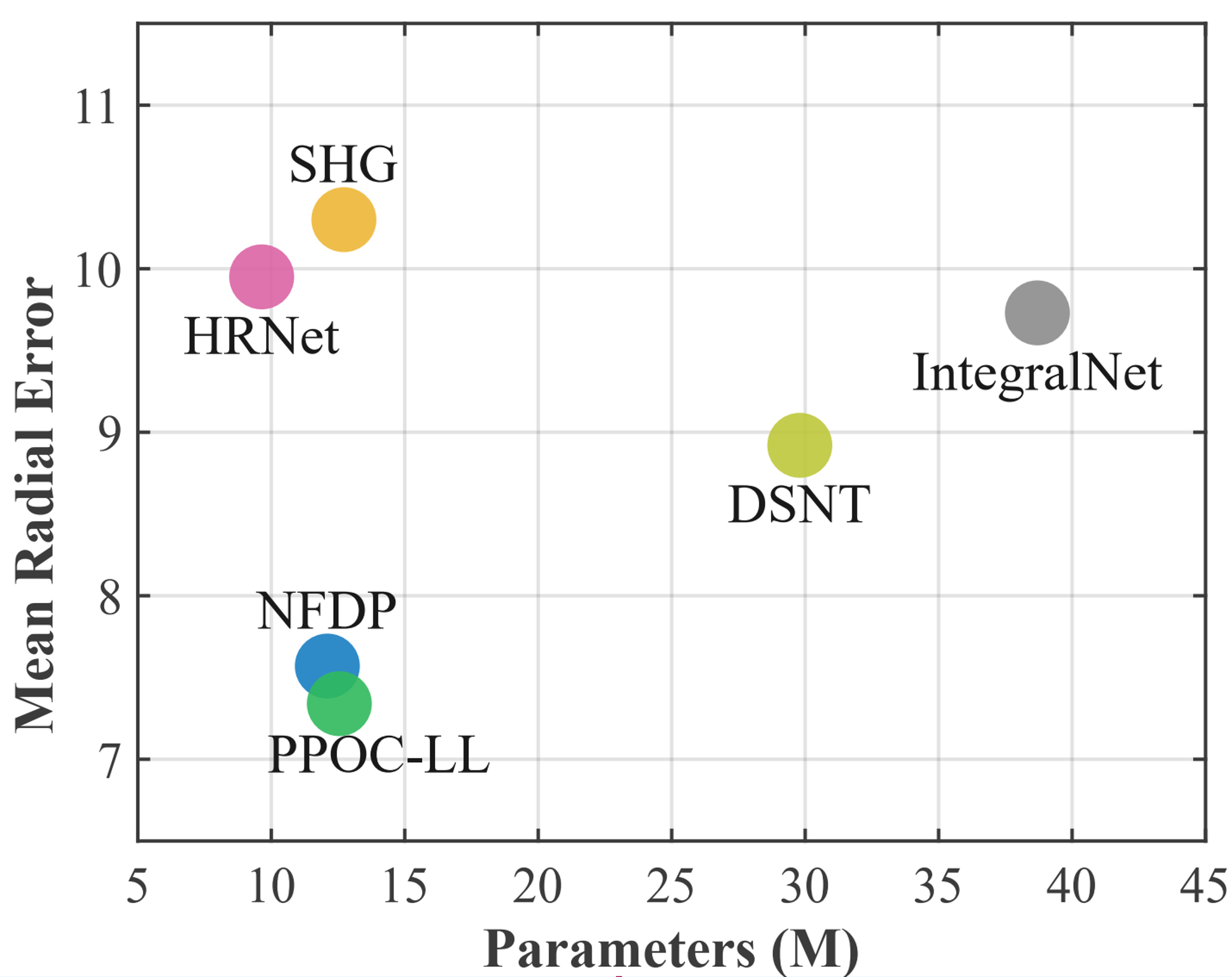}
    \caption{Comparison of different methods in terms of MRE and model size.}
    \label{fig:complexity}
\end{figure}

\textbf{Model Complexity.} Fig.~\ref{fig:complexity} illustrates the trade-off between localization accuracy and model size on the FHU dataset. PPOC-LL achieves the lowest MRE among the evaluated methods while maintaining a relatively compact model size. Compared with NFDP, PPOC-LL achieves improved localization accuracy with only a slight increase in the number of parameters, demonstrating a favorable balance between localization performance and model complexity.

\begin{table}[!t]
    \centering
    \caption{Effectiveness of RP and ER on the CE dataset. The best and second-best results are \textbf{bolded} and \underline{underlined}, respectively.}
    \label{tab:ablation_ce}
    \scriptsize
    \setlength{\tabcolsep}{3.5pt}
    \begin{tabular*}{\columnwidth}{@{\extracolsep{\fill}}ccccccc}
        \toprule
        \multirow{2}{*}{$RP$} & \multirow{2}{*}{$ER$} & \multirow{2}{*}{MRE$\downarrow$} & \multicolumn{4}{c}{SDR$\uparrow$} \\
        \cmidrule(lr){4-7}
        & & & $2.0$mm & $2.5$mm & $3.0$mm & $4.0$mm \\
        \midrule
        & & $1.37$ & $78.48$ & $86.04$ & $91.05$ & $96.46$ \\
        \checkmark & & $1.31$ & \underline{$80.38$} & \underline{$87.50$} & \underline{$91.91$} & \underline{$97.06$} \\
        & \checkmark & \underline{$1.30$} & $80.07$ & $87.45$ & $91.69$ & $96.67$ \\
        \checkmark & \checkmark & \textbf{$1.26$} & \textbf{$82.14$} & \textbf{$88.60$} & \textbf{$92.78$} & \textbf{$97.12$} \\
        \bottomrule
    \end{tabular*}
\end{table}

\begin{table}[!t]
  \centering
  \caption{Effectiveness of RP and ER on the FHU dataset. The best and second best results are \textbf{bolded} and \underline{underlined}, respectively.}
  \label{tab:ablation_fhu}
  \scriptsize
  \setlength{\tabcolsep}{3.5pt}
  \begin{tabular*}{\columnwidth}{@{\extracolsep{\fill}}ccccccc}
    \toprule
    \multirow{2}{*}{$RP$}
    & \multirow{2}{*}{$ER$}
    & \multirow{2}{*}{MRE$\downarrow$}
    & \multicolumn{4}{c}{SDR$\uparrow$} \\
    \cmidrule(lr){4-7}
    & & & $3$px & $4$px & $6$px & $8$px \\
    \midrule
    &
    &
    $8.27$
    & $18.60$
    & $28.18$
    & $50.32$
    & $62.49$ \\

    \checkmark
    &
    & \underline{$7.64$}
    & \underline{$20.17$}
    & \underline{$31.62$}
    & \underline{$53.07$}
    & \underline{$66.24$} \\

    &
    \checkmark
    & $7.78$
    & $19.89$
    & $30.98$
    & $52.84$
    & $66.03$ \\

    \checkmark
    & \checkmark
    & \textbf{$7.34$}
    & \textbf{$22.18$}
    & \textbf{$34.12$}
    & \textbf{$53.91$}
    & \textbf{$67.70$} \\
    \bottomrule
  \end{tabular*}
\end{table}

\begin{table}[!t]
  \centering
  \caption{Effectiveness of RP and ER on the IUGC dataset.
  The best and second-best results are \textbf{bolded} and \underline{underlined}, respectively.}
  \label{tab:ablation_iugc}
  \scriptsize
  \setlength{\tabcolsep}{3.5pt}
  \begin{tabular*}{\columnwidth}{@{\extracolsep{\fill}}ccccccc}
    \toprule
    \multirow{2}{*}{$RP$}
    & \multirow{2}{*}{$ER$}
    & \multirow{2}{*}{MRE$\downarrow$}
    & \multicolumn{3}{c}{Landmark-wise MRE$\downarrow$}
    & \multirow{2}{*}{$\Delta$AoP$\downarrow$ ($^\circ$)} \\
    \cmidrule(lr){4-6}
    & & & $P_{SR}$ & $P_{SL}$ & $F_{HT}$ & \\
    \midrule
    &
    &
    $19.84$
    & $10.38$
    & $14.89$
    & $29.62$
    & $7.30$ \\

    \checkmark
    &
    & $14.17$
    & \underline{$9.79$}
    & \underline{$12.63$}
    & $25.39$
    & \underline{$5.24$} \\

    &
    \checkmark
    & \underline{$14.06$}
    & $9.92$
    & $12.99$
    & \underline{$25.13$}
    & $5.77$ \\

    \checkmark
    & \checkmark
    & \textbf{$12.28$}
    & \textbf{$8.12$}
    & \textbf{$9.49$}
    & \textbf{$19.23$}
    & \textbf{$4.33$} \\
    \bottomrule
  \end{tabular*}
\end{table}

\begin{table}[!t]
  \centering
  \caption{Effect of different numbers of refinement steps $T$ on
  the CE-Test1 dataset. The best results are \textbf{bolded},
  and the second-best ones are \underline{underlined}.}
  \label{tab:ablation_steps}
  \scriptsize
  \begin{tabular*}{\columnwidth}{@{\extracolsep{\fill}}cccccc}
    \toprule
    \multirow{2}{*}{$T$} 
    & \multirow{2}{*}{MRE$\downarrow$} 
    & \multicolumn{4}{c}{SDR$\uparrow$} \\
    \cmidrule(lr){3-6}
    & & 2.0mm & 2.5mm & 3.0mm & 4.0mm \\
    \midrule
    1 & 1.47$_{0.96}$ & 76.95 & 87.19 & 93.23 & 97.93 \\
    3 & 1.15$_{\underline{0.93}}$ & 86.35 & 92.42 & 95.54 & 98.42 \\
    4 & \underline{1.10}$_{\text{\bfnum{0.87}}}$ & 88.04 & \underline{93.12} & 95.82 & \underline{98.53} \\
    5 & \bfnum{1.09}$_{\text{\bfnum{0.87}}}$ & \bfnum{88.49} & \bfnum{93.51} & \underline{95.89} & \underline{98.53} \\
    6 & \underline{1.10}$_{\text{\bfnum{0.87}}}$ & \underline{88.18} & 92.98 & \bfnum{96.00} & \bfnum{98.60} \\
    \bottomrule
  \end{tabular*}
\end{table}

\begin{table}[!t]
  \centering
  \caption{Effect of different tolerance parameters $\gamma$ on
  the CE-Test1 dataset. The best results are \textbf{bolded},
  and the second-best ones are \underline{underlined}.}
  \label{tab:ablation_tolerance}
  \scriptsize
  \begin{tabular*}{\columnwidth}{@{\extracolsep{\fill}}cccccc}
    \toprule
    \multirow{2}{*}{$\gamma$} 
    & \multirow{2}{*}{MRE$\downarrow$} 
    & \multicolumn{4}{c}{SDR$\uparrow$} \\
    \cmidrule(lr){3-6}
    & & 2.0mm & 2.5mm & 3.0mm & 4.0mm \\
    \midrule
    2  & 1.09$_{\text{\underline{0.88}}}$ & 87.72 & \underline{93.16} & 95.75 & \underline{98.53} \\
    3  & \bfnum{1.09}$_{\text{\bfnum{0.87}}}$ & \bfnum{88.49} & \bfnum{93.51} & \underline{95.89} & \underline{98.53} \\
    5  & \underline{1.11}$_{\text{\underline{0.88}}}$ & 87.47 & 92.60 & \bfnum{96.18} & 98.50 \\
    7  & 1.13$_{0.91}$ & \underline{87.86} & 92.84 & 95.86 & \bfnum{98.74} \\
    10 & 1.16$_{\text{\underline{0.88}}}$ & 86.77 & 92.53 & 95.47 & 97.96 \\
    \bottomrule
  \end{tabular*}
\end{table}

\subsection{Ablation Studies}

\textbf{Effectiveness of Individual Components.} In our study, to investigate the individual and combined contributions of the refinement paradigm (RP) and error-aware regularization (ER), we conduct ablation experiments on all three datasets, as reported in Tables~\ref{tab:ablation_ce}, \ref{tab:ablation_fhu}, and \ref{tab:ablation_iugc}.

On the CE dataset, introducing RP reduces the MRE from 1.37 mm to 1.31 mm, while incorporating ER alone reduces the MRE to 1.30 mm. Combining both components further reduces the MRE to 1.26 mm and achieves the highest SDR across all distance thresholds. Similar improvements are observed on the FHU dataset, where RP and ER individually reduce the MRE from 8.27 to 7.64 and 7.78 pixels, respectively. Their combination further reduces the MRE to 7.34 pixels, corresponding to an 11.25\% reduction compared with the baseline. More substantial improvements are observed on the IUGC dataset, where incorporating both components reduces the overall MRE from 19.84 to 12.28 and the AoP error from $7.30^\circ$ to $4.33^\circ$. The consistent improvements across the three datasets demonstrate the complementary benefits of progressive refinement and error-aware regularization.

\textbf{Effect of Refinement Steps.} Table~\ref{tab:ablation_steps} investigates the influence of the number of refinement steps $T$ on the CE-Test1 dataset. Increasing $T$ from 1 to 5 reduces the MRE from 1.47 to 1.09 mm and improves the SDR at 2 mm from 76.95\% to 88.49\%. Further increasing $T$ to 6 yields marginal changes in localization performance, indicating that the benefits of additional refinement steps gradually saturate. Considering the trade-off between localization accuracy and computational cost, we adopt $T=5$ for the CE dataset.

\begin{figure*}[!t]
    \centering
    \includegraphics[width=0.9\textwidth]{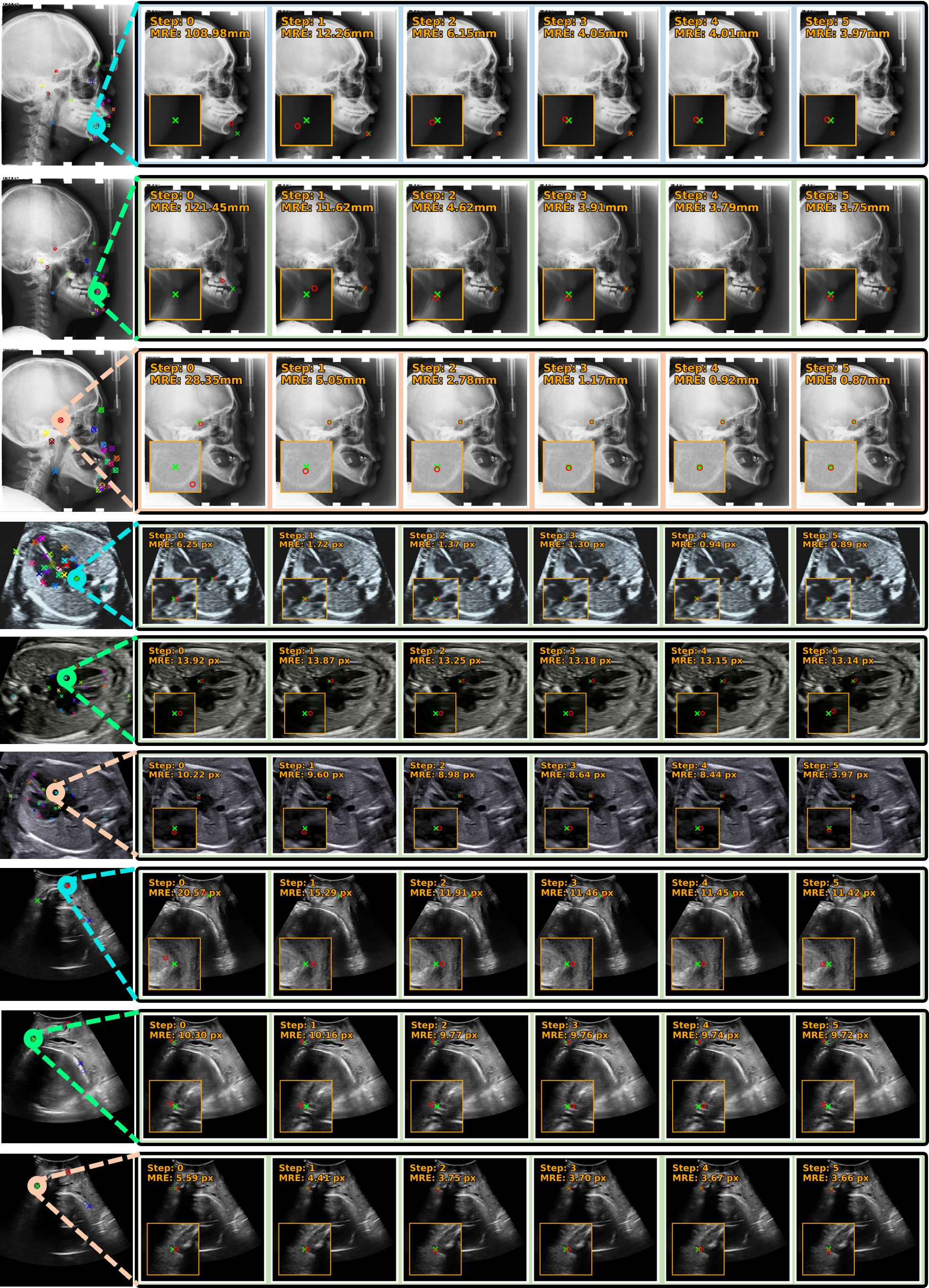}
    \caption{
    Visualization of progressive landmark refinement process on the CE (rows 1-3), FHU (rows 4-6), and IUGC (rows 7-9) datasets. Representative examples illustrate successive coordinate corrections from initial landmark estimates. The zoomed-in panels highlight the spatial relationships and corresponding MREs between predicted landmarks (\textcolor{red}{circles}) and ground-truth landmarks (\textcolor{green}{crosses}) at different refinement steps.}  
    \label{fig:results}
\end{figure*}

Fig.~\ref{fig:results} further visualizes the progressive refinement process on the CE, FHU, and IUGC datasets. Starting from coarse initial estimates, PPOC-LL progressively adjusts landmark positions through successive prototype-guided offset corrections. The refinement trajectories illustrate how the proposed method gradually reduces localization errors across different anatomical regions and imaging modalities.

\textbf{Effect of Error Tolerance.} Table~\ref{tab:ablation_tolerance} investigates the sensitivity of PPOC-LL to the tolerance parameter $\gamma$ on the CE-Test1 dataset. As $\gamma$ varies from 2 to 10, the MRE remains within a relatively narrow range of 1.09--1.16 mm, suggesting that PPOC-LL is relatively insensitive to the choice of $\gamma$ within the evaluated range. Specifically, $\gamma=3$ achieves the joint-lowest MRE and the highest SDR at the relatively strict thresholds of 2 and 2.5 mm. Based on the overall localization performance, we adopt $\gamma=3$ for the CE dataset.

\section{Discussion}
\label{sec:discussion}
The above extensive experimental results demonstrate the effectiveness of PPOC-LL across diverse medical landmark localization tasks. Below, we discuss its methodological advantages, practical implications, and limitations.

\textbf{Progressive Refinement versus Single-stage Localization.} Conventional single-stage landmark localization methods typically estimate landmark positions from global image representations. Although such a formulation is computationally convenient, it may be insufficient for resolving subtle anatomical differences in regions with ambiguous appearances. PPOC-LL revisits intermediate landmark predictions and progressively incorporates local contextual information at different spatial resolutions. Rather than repeatedly extracting image features as in typical cascaded frameworks, PPOC-LL performs successive coordinate corrections on shared feature pyramids. This design allows the model to exploit both broader anatomical context and fine-grained spatial information while maintaining a compact architecture. Results indicate that localization accuracy improves substantially during the early refinement stages but gradually saturates, highlighting the effectiveness of progressive refinement with a limited number of steps.

\textbf{Prototype-guided Matching and Reliability Regularization.} A distinctive aspect of PPOC-LL is that coordinate offsets are derived from spatial matching distributions rather than directly regressed from local features. The learnable landmark-specific prototypes provide explicit semantic references for local feature matching, allowing coordinate corrections to be estimated from the spatial distribution of matching responses. Such a formulation is particularly relevant to medical images, where different anatomical structures may exhibit similar local appearances. Moreover, the matching distribution provides an intermediate confidence measure that can be explicitly regularized using localization errors. The consistent improvements obtained by incorporating error-aware reliability regularization across the three datasets suggest that supervising intermediate matching distributions provides complementary benefits beyond coordinate supervision alone.

\textbf{Applicability across Anatomical Regions and Imaging Modalities.} PPOC-LL consistently improves landmark localization across three datasets with different anatomical structures, imaging characteristics, and numbers of landmarks. Notably, the relative improvements over the ablated baseline are more pronounced on the IUGC dataset than on the CE dataset. One possible explanation is that the localization of pubic symphysis and fetal head landmarks is particularly affected by ambiguous anatomical boundaries and substantial appearance variations, leaving greater room for improvement through successive local corrections. Furthermore, the improved landmark localization on IUGC is accompanied by reduced AoP measurement errors, indicating that these benefits can extend to downstream anatomical measurements. 

Future work will focus on developing adaptive refinement strategies that dynamically adjust search regions and refinement steps according to localization difficulty, and exploring multiple or context-adaptive prototypes to accommodate anatomical appearance variations. We also plan to extend PPOC-LL to 3D and temporal medical images and investigate its generalization across imaging devices and clinical centers.

\section{Conclusion}
\label{sec:conclusion}
In this work, we proposed PPOC-LL, a prototype learning-based progressive offset correction framework for medical landmark localization. By integrating multi-scale dynamic perception, similarity-driven prototype learning, and error-aware reliability regularization, PPOC-LL achieves accurate coarse-to-fine landmark refinement without repeated global feature extraction. Experiments on three datasets spanning different anatomical regions and imaging modalities demonstrate its competitive performance with a compact model architecture. These findings highlight the potential of prototype-guided progressive refinement for accurate medical landmark localization and downstream quantitative clinical measurements.

\bibliographystyle{ieeetr}
\bibliography{ref}
\end{document}